\documentclass[letterpaper,journal]{IEEEtran}
\usepackage{amsmath,amsfonts}
\usepackage{mathtools}
\usepackage{algorithm}
\usepackage{array}
\usepackage[caption=false,font=normalsize,labelfont=sf,textfont=sf]{subfig}
\usepackage{textcomp}
\usepackage{stfloats}
\usepackage{url}
\usepackage{verbatim}
\usepackage{graphicx}
\usepackage{booktabs}
\usepackage{makecell}
\usepackage{cite}
\usepackage{enumitem}
\usepackage{amssymb}
\usepackage{algpseudocode}
\usepackage{etoolbox}

\algrenewcommand{\algorithmicrequire}{\textbf{Input:}}
\algrenewcommand{\algorithmicensure}{\textbf{Output:}}
\def\BibTeX{{\rm B\kern-.05em{\sc i\kern-.025em b}\kern-.08em
    T\kern-.1667em\lower.7ex\hbox{E}\kern-.125emX}}

\makeatletter
\let\NAT@parse\undefined
\makeatother
\usepackage{hyperref}
\hypersetup{
    colorlinks=true,
    linkcolor=blue,
    urlcolor=blue,
    citecolor=blue
}

\begin{document}

\newif\ifanonymous
\anonymousfalse   

\title{Online Learning of Driver-Preferred Lateral References for Personalized Automated Driving}

\ifanonymous

\author{\mbox{}}

\else

\author{Jaeyoon Kim, Zehui Lu, Yuxuan Fang, 
Shaoshuai Mou,~\IEEEmembership{Member, IEEE}, and Junmin Wang,~\IEEEmembership{Fellow, IEEE}
\thanks{Jaeyoon Kim and Junmin Wang are with the Walker Department of Mechanical Engineering,
The University of Texas at Austin, Austin, TX 78712 USA
(e-mails: jaeyooni.kim@utexas.edu, jwang@austin.utexas.edu).}%
\thanks{Zehui Lu is an independent researcher, Fremont, CA 94538 USA
(e-mail: zehuilu789@gmail.com).}%
\thanks{Yuxuan Fang and Shaoshuai Mou are with the School of Aeronautics and Astronautics, Purdue University, West Lafayette, IN 47907 USA
(e-mails: fang394@purdue.edu, mous@purdue.edu).}}

\fi


\IEEEaftertitletext{\vspace{-9mm}}
\maketitle

\begin{abstract}
Mismatch between an automated vehicle's lateral reference and a driver's preferred path may lead to frequent interventions and reduced acceptance. This letter presents a human-centered automation framework for learning individual driver-preferred lateral references online through inverse optimal control and drivers' directional corrections. Drivers supervise automated motion and indicate a leftward or rightward change without taking over steering while a curve-phase-dependent reference is embedded in the optimal control objective. For a given road context sequence, the resulting control gradient is exactly affine in the parameters, allowing each correction to define a linear cut on the feasible reference set. A compact reference polytope is recursively refined, while exact continuous spline-envelope enforcement and offline tracking qualification constrain each deployed reference and its tracked trajectory against prescribed limits. The framework is implemented in a driving simulator and evaluated with 16 drivers across diverse road contexts. Participant-level statistical analysis from human-in-the-loop experiments supports decreasing correction demand over repetitions. The learned references exhibit distinct characteristics across drivers and shared structures across contexts within drivers, with consistently positive ratings of preferred-reference agreement as personalized learning progressed. Gaze entropy generally decreases over repetitions, providing complementary and objective observations of visual behavior during automated vehicle reference adaptation.
\end{abstract}

\vspace{-1mm}

\vspace{-2mm}

\section{Introduction}
\IEEEPARstart{A}{utomated} vehicles (AVs) and advanced driver assistance systems (ADAS) increasingly seek to emulate human-like driving behavior while prioritizing safety and comfort \cite{ard2025energy, yang2021personalized}. However, most AVs still execute a nominal lateral path \cite{kim2026personalized}. Such one-size-fits-all behavior can overlook individual preferences, which are important for trust and acceptance \cite{ma2021drivers}. Automated driving on curved roads is particularly revealing because road curvature and lateral acceleration make reference placement perceptually salient. Human curve-path and lane-following models capture differences in lateral offset across drivers and road geometry \cite{igneczi2025modeling}. A driver may prefer different relative positions in the lane at curve entry, apex, and exit, or favor differently in left- and right-turns, or maintain a lane-relative bias independent of turning direction \cite{igneczi2024curve}. Mismatches between the automated path and the driver's preferred path can provoke driver's repeated takeovers and reduce trust in vehicle automation \cite{ma2021drivers}. These motivate a human-centered automation in which drivers can shape lateral references while continuing to supervise its motion.

Personalized control and planning have been investigated using historical driving data, calibrated driver models, and offline learning methods \cite{nan2025safe}. These approaches can generate human-like or driver-specific trajectories, but they require extensive offline data and implicitly assume that manually demonstrated driving reflects a driver's preferred paths  \cite{nan2023long, vasile2023comfort}. Online preference queries infer preferred trajectories \cite{ran2023online}. Recent frameworks further provide continuous style control \cite{liu2025stage} and adapt pretrained driving policies from steering and pedal interventions\cite{yang2026onlinepolicy}. Directional corrections have also enabled objective learning \cite{jin2022learning}, and certifiable safety-constraint learning has been developed for model predictive control (MPC) \cite{xie2026safe}. 
Building on these capabilities, we address a natural supervisory setting: the driver provides only a desired leftward or rightward path correction, without specifying its magnitude or taking over steering. The challenge is to translate such local feedback into a smooth reference over the curve, while preserving the admissibility of each update in real-time.

\begin{figure*}[!t]
\centering
\includegraphics[width=\textwidth]{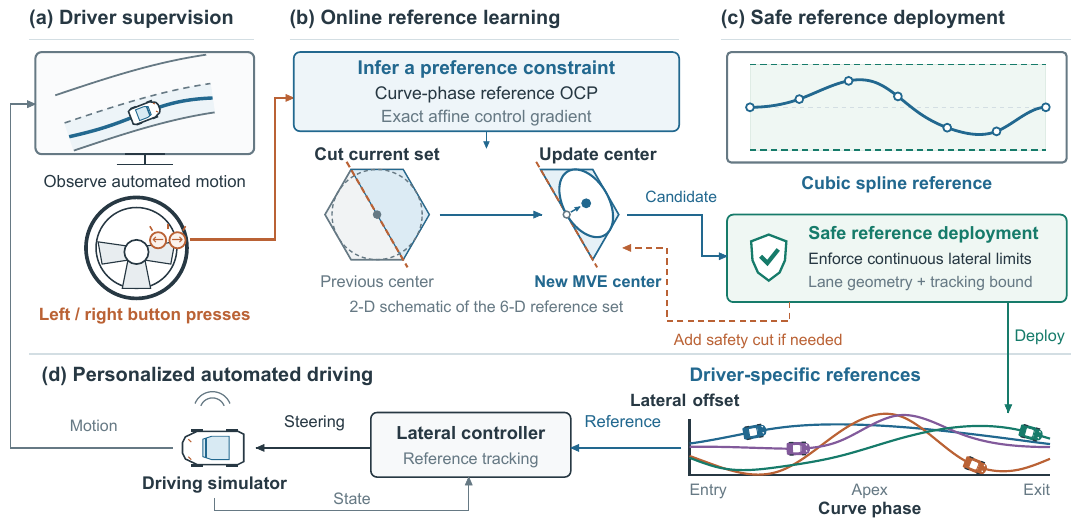}
\vspace{-7mm}
\caption{Safe online personalization of the lateral references procedure. (a) Driver observes vehicle automated motion and provides left/right button corrections. (b) A curve-phase reference OCP supplies the affine gradient for preference constraints. The MVE center of the refined parameter set provides a candidate. (c) Lateral limits account for lane geometry, an offline-qualified tracking error bound, and prescribed margins for safe reference deployment. (d) The lateral controller tracks the personalized online updated references.}
\label{fig:figure 1}
\vspace{-4mm}
\end{figure*}

In this letter, we propose a safe online inverse optimal control (IOC) framework for this supervisory personalization task. Fig.~\ref{fig:figure 1} illustrates how drivers' directional feedback updates a parameterized full-state reference while the tracking controller remains unchanged. Drivers can press the left or right button on the steering wheel while observing the automated motion. A curve-phase-dependent reference is embedded in the optimal control objective. Evaluated along the current optimal trajectory for a given road context sequence, the control gradient is exactly affine in the reference parameters. Each correction produces a linear preference constraint. The feasible reference polytope is recursively refined, and the center of its maximum-volume ellipsoid (MVE) provides the next reference estimate. We enforce the continuous spline-envelope for safe reference deployment, and driver-specific references are generated and embedded into the lateral controller to realize personalized automated driving. The main contributions are as follows: 

\begin{enumerate}[leftmargin=0pt, labelsep=0pt, itemindent=0pt, listparindent=0pt]
  \item[]\makebox[12pt][l]{1)}A supervisory automated driving personalization that learns a continuous, curve-phase-dependent reference from intermittent, directional, and non-quantitative human inputs. 
  \item[]\makebox[12pt][l]{2)}An online reference learning method that combines exact preference constraints, polytope refinement, and safe deployment of the personalized references.
  \item[]\makebox[12pt][l]{3)}A human-in-the-loop validation using multimodal and complementary behavioral, physiological, and subjective measures.
\end{enumerate}

\section{Related Work}
\subsection{Personalized Automated Driving and Human-Centered Automation}
Personalized automated driving has been formulated through reference trajectories, learned costs, and style-conditioned policies \cite{schnelle2016driver}. 
The recorded human driving paths have been smoothed into personalized references before energy-aware trajectory optimization and MPC tracking \cite{sun2024energy}. The studies in \cite{zhou2025privacy, zhou2026personalized} use maximum-entropy inverse reinforcement learning (IRL) to learn individual cost weights for personalized lane-change trajectory generation. In \cite{liu2025stage}, imitation learning is combined with preference-supervised style encoding, and users control generated actions through a continuous style value. Driver comfort and naturalness ratings are associated with vehicle motion, as well as similarities between manual and automated driving measures in \cite{peng2025user}. These studies establish multiple ways to represent personalized motion and support the importance of individual driving behavior \cite{karagulle2024safe}. However, there is a critical distinction for lane-keeping: a demonstrated path describes how a human drove, whereas supervisory feedback expresses how that human wants the automation to move during the interaction. Therefore, we elicit reference changes during human--automation interaction and assess preferred-reference agreement with correction behavior. 

\subsection{Online Adaptation and Learning from Human Feedback}
Online learning methods differ in how they interpret interventions and in what they update \cite{patel2025robot}. 
Decision policies are personalized from takeover demonstrations through continual-learning regularization \cite{yang2025human}, a pretrained lane-keeping policy is adapted using steering and pedal interventions \cite{yang2026onlinepolicy}, model-based intervention learning explicitly utilizes both interventions and non-interventions to extract information about desirable actions \cite{korkmaz2025mile}, rule-based takeover data support post-optimization of an end-to-end policy through iterative imitation and preference optimization \cite{liu2025takead}, and the work in \cite{hagenow2021informing} overlays human corrections on autonomous robot behavior using expert demonstrations. These methods obtain learning signals from control actions, takeover data, or modeled intervention decisions \cite{hu2025accelerating}. Our feedback interface conveys a requested lateral change while steering remains automated. Thus, it does not require the driver to demonstrate the action that should replace the controller's output.

\section{Problem Formulation for Driver-Preferred Lateral Reference Learning}
We consider personalized automated driving in which a supervising driver intermittently requests a leftward or rightward change while control is in automation. The personalization objective is to learn a context-dependent lateral reference from these directional requests, subject to prescribed lateral limits, while retaining the vehicle model and lateral controller.

\subsection{Vehicle Dynamics and Road Contexts}
We define $s$ as arc length along the lane centerline, $V_x$ as the vehicle longitudinal speed, and $\kappa(s)$ as the signed road curvature. The road-relative vehicle state vector $\mathbf{x}$ is
\begin{equation}
\mathbf{x}=
\begin{bmatrix}
d & \dot d & \psi & \dot\psi
\end{bmatrix}^{\top}\in\mathbb{R}^{4},
\label{eq:state_vector}
\end{equation}
where $d$ is the signed lateral displacement from the lane centerline (positive for leftward), and $\psi$ is the vehicle heading relative to the road tangent. Dots represent the time derivatives. Under the small-angle bicycle-model assumptions, the lateral vehicle dynamics can be discretized: 
\begin{equation}
\mathbf{x}_{k+1}=\mathbf{A}_{\mathrm{d}}\mathbf{x}_k
+\mathbf{B}_{\mathrm{d}} u_k+\mathbf{E}_{\mathrm{d}} \kappa_k,
\label{eq:discrete_dynamics}
\end{equation}
where $u_k\in\mathbb{R}$ is the steering input and the matrices are obtained at sampling time $\Delta t$. The vehicle parameters and longitudinal speed are assumed constant during experiments, whereas the road curvature sequence is obtained from the known road geometry. A road context $c$ is featured by its geometry and turn direction. For each context $c$, the curve entry and exit positions
are denoted by $s_c^{\mathrm{in}}$ and $s_c^{\mathrm{out}}$. The normalized curve phase $\tau_c$ is defined by
\begin{equation}
\tau_c(s)=\frac{\theta_c(s)}{\pi}\in[0,1],
\label{eq:normalized_curve_phase}
\end{equation}
where $\theta_c(s)$ is the accumulated magnitude of road-heading change from curve entry. For the constant-radius semicircular curves, 

\begin{equation}
\theta_c(s)=|\kappa_c|\bigl(s-s_c^{\mathrm{in}}\bigr),
\quad s\in[s_c^{\mathrm{in}},s_c^{\mathrm{out}}],
\label{eq:curve_angle}
\end{equation}
where $\tau_c$ can increase from zero to one in both turn directions. This coordinate aligns relative positions across curves of different lengths so that physical curvature and spatial derivatives remain context-dependent.

\subsection{Curve-Phase Reference Parameterization}
For context $c$, the driver-preferred lateral reference is parameterized as
\begin{equation}
d_{\mathrm{ref},c}(s;\boldsymbol{\beta}_c)=
\boldsymbol{\phi}_c(s)^{\top}\boldsymbol{\beta}_c,
\label{eq:curve_reference_offset}
\end{equation}
where $\boldsymbol{\phi}_c(s)\in\mathbb{R}^{6}$ is a clamped cubic spline basis and
\begin{equation}
\boldsymbol{\beta}_c=
\begin{bmatrix}
\beta_{c,1} & \cdots & \beta_{c,6}
\end{bmatrix}^{\top}\in\mathbb{R}^{6}
\label{eq:curve_parameter_vector}
\end{equation}
includes the unknown reference parameters, which correspond to six anchor phases along a semicircular curve
\begin{equation}
\tau_i=\frac{2i-1}{12},\quad i=1,\ldots,6.
\label{eq:anchor_locations}
\end{equation}

The six-clamped parameter set provides a low-dimensional representation capable of expressing entry-, mid-curve-, and exit-dependent preferences while retaining a compact search space from directional feedback \cite{igneczi2024curve}. Each context maintains its own parameter vector, and no equality or symmetry is imposed across radii or turn directions. The spline is defined over an extended support
$\mathcal{S}_c=[s_c^-,s_c^+]$, with
$s_c^-<s_c^{\mathrm{in}}$ and $s_c^+>s_c^{\mathrm{out}}$, which includes finite approach and departure intervals on the adjoining straights. At its endpoints, the reference satisfies
\begin{equation}
\begin{aligned}
d_{\mathrm{ref},c}(s_c^{\pm};\boldsymbol{\beta}_c)&=0,
\quad
d'_{\mathrm{ref},c}(s_c^{\pm};\boldsymbol{\beta}_c)&=0,
\end{aligned}
\label{eq:reference_endpoint_conditions}
\end{equation}
where primes denote derivatives with respect to physical arc length $s$. The spline is twice continuously differentiable within its support. This construction enables smooth preparation before curve entry and after curve exit, avoiding an abrupt reference change at the geometric curve boundaries.

Under the constant-speed and small-angle Frenet approximation, we define a nominal full-state reference $\mathbf{x}_{\mathrm{ref},c} \in \mathbb{R}^4$ whose desired heading follows the reference-path tangent: 
\begin{equation}
\begin{aligned}
\mathbf{x}_{\mathrm{ref},c}(s;\boldsymbol{\beta}_c)
&=
\begin{bmatrix}
d_{\mathrm{ref},c} \\
V_x d'_{\mathrm{ref},c} \\
d'_{\mathrm{ref},c} \\
V_x d''_{\mathrm{ref},c}
\end{bmatrix}
=
\mathbf{S}_c(s)\boldsymbol{\beta}_c,
\;
\mathbf{S}_c(s)
\in\mathbb{R}^{4\times6}.
\end{aligned}
\label{eq:reference_state_mapping}
\end{equation}

\subsection{Reference-Parameterized Optimal Control Problem}
At the $i$-th correction time $t_i$, an $N$-step optimal control problem (OCP) provides a reference-dependent motion model for interpreting the directional feedback. For the active context, we omit the subscript $c$ for brevity. The initial state is measured at $t_i$, and the predicted road sequence is constructed as
\begin{equation}
\begin{aligned}
s_k&=s(t_i)+kV_x\Delta t, \quad \kappa_k=\kappa(s_k),\quad k=0,\ldots,N,
\end{aligned}
\label{eq:exogenous_road_sequence}
\end{equation}
where the reference mapping remains active over its extended support. We define the control sequence $\mathbf{U}$ and the tracking error $\mathbf{e}_k$ with the full-state reference mapping matrix $\mathbf{S}_k$
\begin{equation}
\begin{aligned}
\mathbf{U}
&=
\begin{bmatrix}
u_0 & u_1 & \cdots & u_{N-1}
\end{bmatrix}^{\top} \in \mathbb{R}^N,
\\[1mm]
\mathbb{R}^4 \ni \mathbf{e}_k
&=
\mathbf{x}_k
-
\mathbf{S}_k\boldsymbol{\beta},
\qquad
\mathbf{S}_k
=
\mathbf{S}(s_k) \in \mathbb{R}^{4 \times 6}.
\end{aligned}
\label{eq:input_and_tracking_error}
\end{equation}

For an arbitrary reference parameter vector $\boldsymbol{\beta} \in \mathbb{R}^6$, the optimal control sequence $\mathbf{U}^{\star}$ is defined by
\begin{equation}
\begin{aligned}
\mathbf{U}^{\star}(\boldsymbol{\beta})
&=\underset{\mathbf{U}}{\arg\min}\;
J(\mathbf{U};\boldsymbol{\beta}),\\
J(\mathbf{U};\boldsymbol{\beta})
&\coloneqq\sum_{k=0}^{N-1}
\left(\mathbf{e}_k^{\top}\mathbf{Q}\mathbf{e}_k+Ru_k^2\right)
+\mathbf{e}_N^{\top}\mathbf{Q}_{\mathrm f}\mathbf{e}_N,
\end{aligned}
\label{eq:reference_optimization}
\end{equation}
subject to
\begin{equation}
\begin{aligned}
\mathbf{x}_{k+1}
&=\mathbf{A}_{\mathrm d}\mathbf{x}_k
+\mathbf{B}_{\mathrm d}u_k+\mathbf{E}_{\mathrm d}\kappa_k,\\
\mathbf{x}_0&=\mathbf{x}(t_i),\quad k=0,\ldots,N-1,
\end{aligned}
\label{eq:reference_optimization_constraints}
\end{equation}
where $\mathbf{Q} \succeq 0$, $\mathbf{Q}_{\mathrm{f}} \succeq 0$, and $R > 0$ are prescribed state, terminal, and steering weights. Only $\boldsymbol{\beta}$ is adapted online. After eliminating the predicted states, $R > 0$ makes the OCP strongly convex in $\mathbf{U}$, with a unique optimum. At the $ i$-th event, it is solved using the current estimate, yielding $\mathbf{U}_i^{\star}=\mathbf{U}^{\star}(\boldsymbol{\beta}_{i-1})$. The OCP is used to interpret feedback, and the lateral controller tracks the deployed reference during automated driving. Across the $N$-step horizon in \eqref{eq:reference_optimization}, longitudinal motion and road geometry are treated as exogenous to the optimization problem \eqref{eq:reference_optimization}, and its reference mapping satisfies
\begin{equation}
\frac{\partial\mathbf{S}_k}{\partial\mathbf{U}}=\mathbf{0},
\quad k=0,\ldots,N,
\label{eq:reference_exogeneity}
\end{equation}
which indicates that $\{\mathbf{S}_k\}_{k=0}^{N}$ is independent of $\mathbf{U}$. 

\section{IOC-Based Online Learning of Driver-Preferred Lateral References}
Each directional correction refines the reference parameters set consistent with the driver's feedback. This section derives the exact affine control gradient, develops the online reference update, and specifies the conditions for safe reference deployment. Algorithm~\ref{alg:safe_online_reference_learning} integrates these steps for each road context.
\subsection{Exact Affine Control Gradient Structure}
For the initial state and exogenous road sequence, expanding the tracking objective in \eqref{eq:reference_optimization} gives
\begin{equation}
J(\mathbf{U};\boldsymbol{\beta})=J_0(\mathbf{U})+
\mathbf{q}(\mathbf{U})^{\top}\boldsymbol{\beta}+\boldsymbol{\beta}^{\top}
\mathbf{G}
\boldsymbol{\beta},
\label{eq:expanded_reference_objective}
\end{equation}
where the predicted states are functions of $\mathbf{U}$ and 
\begin{equation}
\begin{aligned}
J_0(\mathbf{U})&\triangleq\sum_{k=0}^{N-1}
\left(
\mathbf{x}_k^{\top}\mathbf{Q}\mathbf{x}_k+R u_k^2
\right)
+\mathbf{x}_N^{\top}\mathbf{Q}_{\mathrm{f}}\mathbf{x}_N,
\\
\mathbf{q}(\mathbf{U})&\triangleq-2
\left(
\sum_{k=0}^{N-1}\mathbf{S}_k^{\top}\mathbf{Q}\mathbf{x}_k+\mathbf{S}_N^{\top}\mathbf{Q}_{\mathrm{f}}
\mathbf{x}_N
\right),
\\
\mathbf{G}&\triangleq\sum_{k=0}^{N-1}\mathbf{S}_k^{\top}\mathbf{Q}\mathbf{S}_k+
\mathbf{S}_N^{\top}\mathbf{Q}_{\mathrm{f}}\mathbf{S}_N.
\end{aligned}
\label{eq:expanded_reference_terms}
\end{equation}

By \eqref{eq:reference_exogeneity}, $\mathbf{G}$ is independent of $\mathbf{U}$, so
\begin{equation}
\nabla_{\mathbf{U}}
\left(\boldsymbol{\beta}^{\top}\mathbf{G}\boldsymbol{\beta}\right)
=\mathbf{0}.
\label{eq:quadratic_term_gradient_zero}
\end{equation}

Differentiating the remaining terms therefore yields
\begin{equation}
\begin{aligned}
\nabla_{\mathbf{U}}J(\mathbf{U};\boldsymbol{\beta})
&=\nabla_{\mathbf{U}}J_0(\mathbf{U})
+\left(\frac{\partial\mathbf{q}(\mathbf{U})}{\partial\mathbf{U}}\right)^{\top}
\boldsymbol{\beta}\\
&=\mathbf{c}(\mathbf{U})+\mathbf{H}(\mathbf{U})\boldsymbol{\beta},
\end{aligned}
\label{eq:affine_control_gradient}
\end{equation}
where
\begin{equation}
\begin{aligned}
\;\mathbf{c}(\mathbf{U})
=
\nabla_{\mathbf{U}}J_0(\mathbf{U})\in\mathbb{R}^{N},
\mathbf{H}(\mathbf{U})=
\left(
\frac{\partial \mathbf{q}(\mathbf{U})}{\partial \mathbf{U}}
\right)^{\top}\in\mathbb{R}^{N\times 6},
\end{aligned}
\label{eq:affine_gradient_terms}
\end{equation}
where this reformulation shows that although the tracking cost is quadratic in the reference parameters, its control gradient is exactly affine in them, without linearization with respect to $\boldsymbol{\beta}$.

\subsection{Directional Preference Constraints and Online Update}
 
At correction $i$, the requested lateral change $a_i$ is encoded 
\begin{equation}
a_i=\alpha_c \sigma_i,\qquad\sigma_i=
\begin{cases}
+1, & \text{leftward correction},\\
-1, & \text{rightward correction},
\end{cases}
\label{eq:signed_correction}
\end{equation}
where $\alpha_c>0$ is an arbitrary fixed scale used only for numerical scaling. The stacked correction direction in the control sequence space is 
\begin{equation}
\mathbf{a}_i=a_i
\begin{bmatrix}
1 & 0 & \cdots & 0
\end{bmatrix}^{\top}
\in
\mathbb{R}^{N},
\label{eq:correction_direction_vector}
\end{equation}
where only the first element is nonzero because feedback is associated with the current control instance. Let $\boldsymbol{\beta}^{\star}$ represent a context-specific reference vector consistent with the driver's latent preference. We interpret each correction as a locally cost-decreasing direction under this preference:
\begin{equation}
\mathbf{a}_i^{\top}\nabla_{\mathbf{U}}J
\left(\mathbf{U}_i^{\star};\boldsymbol{\beta}^{\star}\right)<0.
\label{eq:directional_preference_condition}
\end{equation}
As this preference condition is invariant to positive scaling of $\mathbf{a}_i$, the driver does not need to specify a correction magnitude.

Evaluate \eqref{eq:affine_control_gradient} at $\mathbf{U}_i^{\star}$ and hold that sequence fixed while considering candidate references:
\begin{equation}
\begin{aligned}
\nabla_{\mathbf{U}}J(\mathbf{U}_i^{\star};\boldsymbol{\beta})
&=\mathbf{c}_i+\mathbf{H}_i\boldsymbol{\beta}\\
\mathbf{c}_i&=\mathbf{c}(\mathbf{U}_i^{\star}),\quad
\mathbf{H}_i=\mathbf{H}(\mathbf{U}_i^{\star}).
\end{aligned}
\label{eq:current_affine_gradient}
\end{equation}

The resulting linear preference condition is represented by the half-space $\mathcal{H}_i$
\begin{equation}
\mathcal{H}_i=
\left\{
\boldsymbol{\beta}\in\mathbb{R}^{6}
\;\middle|\;
\mathbf{h}_i^{\top}\boldsymbol{\beta}+b_i\leq 0
\right\}
\label{eq:directional_preference_halfspace}
\end{equation}
where
\begin{equation}
\mathbf{h}_i=\mathbf{H}_i^{\top}\mathbf{a}_i\in\mathbb{R}^{6},\quad
b_i=\mathbf{a}_i^{\top}\mathbf{c}_i.
\label{eq:directional_preference_parameters}
\end{equation}

Substituting \eqref{eq:current_affine_gradient} into  \eqref{eq:directional_preference_condition} shows that $\boldsymbol{\beta}^{\star}$ lies on the retained side. Furthermore, for an exact solution of the unconstrained OCP, stationarity gives 
\begin{equation}
\mathbf{h}_i^{\top}\boldsymbol{\beta}_{i-1}+b_i=0,
\label{eq:current_estimate_hyperplane}
\end{equation}
where the correction-induced hyperplane passes through the current estimate $\boldsymbol{\beta}_{i-1}$. Let $\Theta_{i-1}$ denote the current compact reference-search polytope. The preference update produces
\begin{equation}
\widehat\Theta_i\gets\Theta_{i-1}\cap\mathcal{H}_i.
\label{eq:candidate_feasible_set}
\end{equation}

For a compact working polytope with nonempty interior, after the cutting-plane reference update, its next candidate is chosen as the center of the MVE inscribed in $\widehat\Theta_i$ \cite{jin2022learning}
\begin{equation}
\begin{gathered}
\widehat{\Theta}_i
=
\left\{
\boldsymbol{\beta}
\;\middle|\;
\mathbf{F}_i\boldsymbol{\beta}
\leq
\mathbf{g}_i
\right\},
\\
(\mathbf{C}_i^{\star},\mathbf{d}_i^{\star})
=
\underset{\mathbf{C}\in\mathbb{S}_{++}^{6},\,\mathbf{d}\in\mathbb{R}^{6}}
{\arg\max}
\;
\log\det\mathbf{C},
\\
\begin{aligned}
\text{subject to}\quad
&\|\mathbf{C}\mathbf{f}_{j,i}\|_2
+\mathbf{f}_{j,i}^{\top}\mathbf{d}
\leq g_{j,i},\quad j=1,\ldots,m_i,
\end{aligned}
\end{gathered}
\label{eq:mve_reference_update}
\end{equation}
where $\mathbf{f}_{j,i}^{\top}$ is the $j$th row of
$\mathbf{F}_i\in\mathbb{R}^{m_i\times6}$ and $g_{j,i}$ is the
corresponding element of $\mathbf{g}_i\in\mathbb{R}^{m_i}$.
The shape matrix $\mathbf{C}_i^{\star}$ and center
$\mathbf{d}_i^{\star}$ define the inscribed ellipsoid. The candidate $\boldsymbol{\beta}_i^{\mathrm{cand}}=\mathbf{d}_i^{\star}$ is checked before deployment.

\subsection{Safe Reference Deployment and Tracking Qualification}
The preference update identifies a driver-consistent reference candidate but does not by itself ensure continuous reference admissibility. For lane width $W_{\mathrm{lane}}$,
vehicle width $W_{\mathrm{veh}}$, and prescribed clearance
$m_{\mathrm{safety}}>0$, the available lateral displacement of the vehicle center of gravity is
\begin{equation}
E_{\mathrm{lane}}=\frac{W_{\mathrm{lane}}-W_{\mathrm{veh}}}{2}-
m_{\mathrm{safety}}.
\label{eq:available_lateral_margin}
\end{equation}

With an offline-qualified tracking-error bound $\bar e_y$ and additional robustness margin $m_{\mathrm{rob}}>0$, the admissible reference displacement is selected as  
\begin{equation}
d_{\max}=E_{\mathrm{lane}}-\bar{e}_y-m_{\mathrm{rob}}.
\label{eq:maximum_lateral_offset}
\end{equation}

Using the spline support $\mathcal{S}_c$ in context $c$, a spatial grid $\mathcal{G}_0=\{s_{\ell}\}_{\ell=1}^{n_g}\subset\mathcal{S}_c$, where $n_g$ is the number of grid points and $\ell$ indexes their locations, initializes the search polytope:
\begin{equation}
\Theta_0=\left\{\boldsymbol{\beta}\;\middle|\;
\begin{aligned}
&\underline{\boldsymbol{\beta}}\leq\boldsymbol{\beta}
\leq\overline{\boldsymbol{\beta}},\\
&|\boldsymbol{\phi}_c(s_\ell)^{\top}\boldsymbol{\beta}|
\leq d_{\max},\quad s_\ell\in\mathcal{G}_0
\end{aligned}\right\},
\label{eq:initial_reference_feasible_set}
\end{equation}
where continuous admissibility is enforced separately for every candidate MVE center. Since $d_{\mathrm{ref}}(s_{\ell};\boldsymbol{\beta})=\boldsymbol{\phi_c}(s_{\ell})^{\top}\boldsymbol{\beta}$ is affine in $\boldsymbol{\beta}$, the envelope conditions are linear. The box bounds contain $\mathbf0$. Grid constraints initialize the search, and each candidate receives a continuous check over the entire support: 
\begin{equation}
\rho_c(\boldsymbol{\beta})=
\max_{s \in \mathcal{S}_c}
\left|
\boldsymbol{\phi}_c(s)^{\top}\boldsymbol{\beta}
\right|.
\label{eq:continuous_admissibility_measure}
\end{equation}

For the piecewise-cubic reference, checking every knot and real stationary point inside each segment gives the continuous maximum. If a candidate $\boldsymbol{\beta}_i^{\mathrm{cand}}$ violates the envelope ($\rho_c(\boldsymbol{\beta}_i^{\mathrm{cand}})>d_{\max}$) at $s^{\star}$, which is a maximizing location, the linear safety cut
\begin{equation}
\operatorname{sgn}
\left(
d_{\mathrm{ref},c}
\left(
s^{\star};
\boldsymbol{\beta}_i^{\mathrm{cand}}
\right)
\right)
\boldsymbol{\phi}_c(s^{\star})^{\top}
\boldsymbol{\beta}
\leq d_{\max}
\label{eq:continuous_safety_cut}
\end{equation}
is added to $\widehat\Theta_i$, and the MVE is recomputed. This cut excludes the violating candidate and preserves every reference satisfying the continuous envelope. Once the candidate passes, the update is committed as
\begin{equation}
\Theta_i\gets\widehat\Theta_i,\quad
\boldsymbol{\beta}_i\gets\boldsymbol{\beta}_i^{\mathrm{cand}},
\quad \rho_c(\boldsymbol{\beta}_i)\leq d_{\max}.
\label{eq:certified_reference_commit}
\end{equation}

For offline qualification, the continuously admissible parameter set $\mathcal{B}_c$ is defined as
\begin{equation}
\mathcal{B}_c=\left\{\boldsymbol{\beta}\;\middle|\;
\underline{\boldsymbol{\beta}}\leq\boldsymbol{\beta}
\leq\overline{\boldsymbol{\beta}},\;
\rho_c(\boldsymbol{\beta})\leq d_{\max}\right\}.
\label{eq:continuous_admissible_parameter_set}
\end{equation}

For this setup, the lateral tracking error is affine in $\boldsymbol{\beta}$:
\begin{equation}
\begin{aligned}
e_{y,c,k}(\boldsymbol{\beta})
&=r_{0,c,k}+\mathbf{r}_{c,k}^{\top}\boldsymbol{\beta},\\
e_{y,c}^{\mathrm{wc}}
&=\max_{\substack{k\\
\boldsymbol{\beta}\in\mathcal{B}_c}}
\left|e_{y,c,k}(\boldsymbol{\beta})\right|,
\end{aligned}
\label{eq:worst_case_and_qualification}
\end{equation}
where $k$ indexes the qualification rollout, and the coefficients are determined by its tracking model, road sequence, and initial conditions. The context-wise worst case $e_{y,c}^{\mathrm{wc}}$ is computed offline by linear programming (LP) with the same continuous-envelope separation cuts. The controller is qualified over the considered context set $\mathcal C$ when
$\max_{c\in\mathcal C}e_{y,c}^{\mathrm{wc}}\leq\bar e_y$. Under this qualified tracking-error bound, every certified reference gives
\begin{equation}
\begin{aligned}
|d_{c,k}|
&\leq |d_{\mathrm{ref},c,k}|+|e_{y,c,k}|\\
&\leq d_{\max}+\bar e_y
=E_{\mathrm{lane}}-m_{\mathrm{rob}},
\end{aligned}
\label{eq:main_lateral_safety_bound}
\end{equation}
where the tracking-error bound $\bar e_y$ is set from the LP qualification that covers the entire admissible parameter set. Tracking during online reference updates is evaluated in Sec.~\ref{sec:tracking_evaluation}.

\subsection{Integrated Online Learning Algorithm}
Algorithm~\ref{alg:safe_online_reference_learning} retains a separate $(\Theta_i,\boldsymbol\beta_i)$ for each driver and context across repeated drives. Corrections are eligible within the curved segment. 
The reference and search set are committed after the safety check. 
The safe admissible reference parameter set $\mathcal{P}_{c,i}$ is defined ($\mathcal{P}_{c,i}\coloneqq
\Theta_i \cap \mathcal{B}_c$). Suppose there is one $\boldsymbol{\beta}^{\star}\in\mathcal{P}_{c,0}$
satisfying \eqref{eq:directional_preference_condition} for every correction in that context, with exact computations and a well-defined MVE update, preference cuts preserve $\boldsymbol{\beta}^{\star}$, and safety cuts preserve $\mathcal{B}_c$. Therefore, each committed update satisfies
\begin{equation}
\boldsymbol{\beta}^{\star}\in\mathcal{P}_{c,i},\quad
\boldsymbol{\beta}_i\in\mathcal{P}_{c,i},\quad
\mathcal{P}_{c,i}\subseteq\mathcal{P}_{c,i-1}.
\label{eq:main_set_consistency}
\end{equation}

\begin{algorithm}[t]
\caption{Safe Online Learning of a Driver-Preferred Lateral Reference}
\label{alg:safe_online_reference_learning}
\begin{algorithmic}[1]
\Require Context $c$ and spline basis $\boldsymbol{\phi}_c$; OCP model, weights, and horizon; qualified lateral controller and $\bar e_y$;
parameter bounds, $d_{\max}$, and grid $\mathcal G_0$
\Ensure Deployed references $\{\boldsymbol{\beta}_i\}$ and retained
search polytopes $\{\Theta_i\}$
\Statex \textit{Initialize once per driver and context:}
\State Form $\Theta_0$ using \eqref{eq:initial_reference_feasible_set}
\State $\boldsymbol{\beta}_0\gets\mathbf 0$; $i\gets0$
\While{automated driving in context $c$ is active}
    \State Track $\mathbf x_{\mathrm{ref},c}(s;\boldsymbol{\beta}_i)$
    with the fixed lateral controller
    \If{an eligible direction $\sigma_{i+1}$ is received}
        \State Measure $\mathbf x_0$ and form the road sequence
        using \eqref{eq:exogenous_road_sequence}
        \State Solve \eqref{eq:reference_optimization}--\eqref{eq:reference_optimization_constraints}
        at $\boldsymbol{\beta}_i$ to obtain $\mathbf U_{i+1}^{\star}$
        \State Encode $\mathbf a_{i+1}$ using
        \eqref{eq:signed_correction}--\eqref{eq:correction_direction_vector}
        \State Evaluate $\mathbf H_{i+1},\mathbf c_{i+1}$ using
        \eqref{eq:current_affine_gradient}
        \State Form $\mathbf h_{i+1},b_{i+1}$ and $\mathcal H_{i+1}$
        using \eqref{eq:directional_preference_halfspace}--\eqref{eq:directional_preference_parameters}
        \State $\widehat\Theta\gets\Theta_i\cap\mathcal H_{i+1}$
        \Repeat
            \State $(\mathbf C^{\star},\mathbf d^{\star})
            \gets\operatorname{MVE}(\widehat\Theta)$ via
            \eqref{eq:mve_reference_update}
            \State $\boldsymbol{\beta}^{\mathrm{cand}}\gets\mathbf d^{\star}$
            \State Find $\rho_c(\boldsymbol{\beta}^{\mathrm{cand}})$
            and a maximizing $s^{\star}$
            \If{$\rho_c(\boldsymbol{\beta}^{\mathrm{cand}})>d_{\max}$}
                \State Append the safety cut
                \eqref{eq:continuous_safety_cut} to $\widehat\Theta$
            \EndIf
        \Until{$\rho_c(\boldsymbol{\beta}^{\mathrm{cand}})\leq d_{\max}$}
        \State $(\Theta_{i+1},\boldsymbol{\beta}_{i+1})
        \gets(\widehat\Theta,\boldsymbol{\beta}^{\mathrm{cand}})$
        \State Deploy $\boldsymbol{\beta}_{i+1}$; $i\gets i+1$
    \EndIf
\EndWhile
\end{algorithmic}
\end{algorithm}

\section{Human-in-the-loop Experimentation}
We evaluate the proposed framework through offline tracking qualification, an online human-pilot stress test, and a 16-participant driving simulator study. Behavioral, subjective, and gaze measures provide complementary evidence.

\subsection{Experimental Setup and Protocol}
\begin{figure}
  \centering
  \subfloat[]{%
    \includegraphics[width=0.7\linewidth]{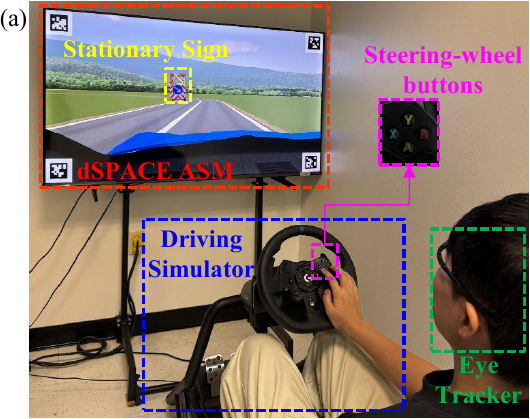}
    \label{fig:figure 2a}
  }\\[-6mm]
  \subfloat[]{%
    \includegraphics[width=0.7\linewidth]{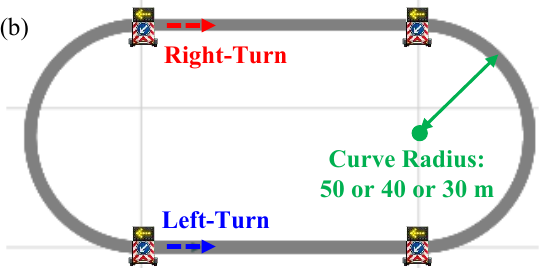}
    \label{fig:figure 2b}
  }\\[-6mm]
  \caption{Human-in-the-loop setup.
  (a) The supervisory driving-simulator setup.
  (b) The closed-loop test track with left- and right-turn curves.}
  \label{fig:figure 2}
  \vspace{-2mm}
\end{figure}

Fig.~\ref{fig:figure 2a} shows the human-in-the-loop driving simulator using dSPACE Automotive Simulation Models (ASM). Participants supervised automated motion without steering, and requested leftward or rightward changes using the steering wheel's X and B buttons. An eye tracker recorded gaze throughout the experiments. As illustrated in Fig.~\ref{fig:figure 2b}, the closed-loop track comprised two straights and two semicircular curves. The automated vehicle drove in the second lane of a two-lane road. Radii of 50, 40, and 30 m and both turn directions formed six road contexts, presented in randomized order. Stationary virtual signs marked the curve intervals in which corrections were enabled. Following practice, each context comprised four curved segments. In Repetition 1 (R1), participants observed the vehicle's default trajectory without feedback. In R2--R4, they could provide corrections whenever a lateral change was preferred. After each context, participants completed the same six-item, seven-point Likert questionnaire, designed under an institutional review board (IRB)-approved protocol. Sixteen licensed drivers provided informed consent under IRB approval.

\subsection{Tracking Qualification and Online Safety Evaluation}
\label{sec:tracking_evaluation}
The fixed lateral controller was qualified offline in all six contexts. All worst-case lateral tracking error values remained below the prescribed qualification bound ($\bar{e}_y=0.10$~m), as summarized in Table~\ref{tab:table 1}. An additional driving simulator stress test assessed the online learning and tracking implementation under persistent one-sided corrections. In each context, a human operator continuously applied feedback in one direction until the maximum change between successive reference profiles remained below a prescribed threshold for consecutive updates. This deliberately non-preferential test examined three properties: convergence of the learned reference, preservation of the continuous reference envelope, and tracking of an extreme admissible reference. Across all six contexts, the learned reference remained within the prescribed envelope within numerical resolution. With remaining margin defined as $E_{\mathrm{lane}}-\max_k|d_{c,k}|$, the minimum was 0.1336 m, exceeding the prescribed robustness margin ($m_{\mathrm{rob}}=0.10$~m).

\begin{table}[t]
\caption{Offline tracking qualification and online stress-test margins.}
\label{tab:table 1}
\centering
\small
\setlength{\tabcolsep}{4pt}
\renewcommand{\arraystretch}{1.1}
\begin{tabular}{cccc}
\toprule
\makecell{Radius\\{[m]}} &
\makecell{LP-qualified\\max. $|e_y|$ [m]} &
\makecell{Stress-test\\max. $|d|$, L/R [m]} &
\makecell{Remaining\\margin, L/R [m]} \\
\midrule
50 & 0.0660 & 0.5796 / 0.5724 & 0.1704 / 0.1776 \\
40 & 0.0743 & 0.5907 / 0.5837 & 0.1593 / 0.1663 \\
30 & 0.0899 & 0.6164 / 0.6120 & 0.1336 / 0.1380 \\
\bottomrule
\end{tabular}
\end{table}

\subsection{Driver-Specific Reference Learning and Driver-Associated Profile from Cross-Radius Analysis}
\begin{figure}
\centering
\includegraphics[width=0.9\linewidth]{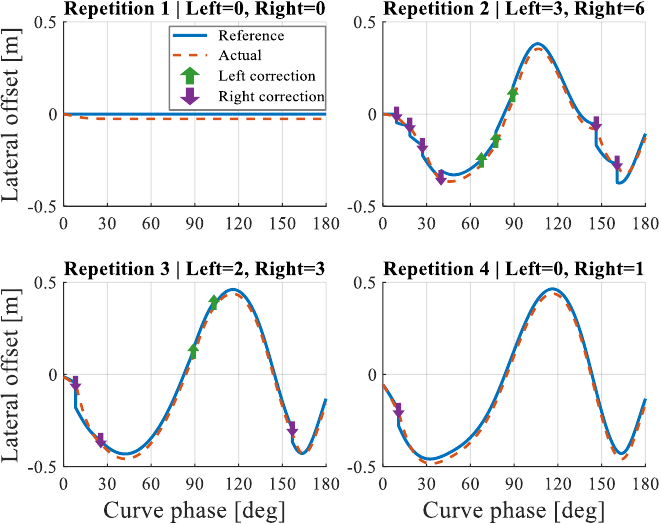}
\vspace{-3mm}
\caption{Representative online reference personalization over repetitions.}
\label{fig:figure 3}
\vspace{-5mm}
\end{figure}

Fig.~\ref{fig:figure 3} describes online personalization for a representative participant in a left-turn context. After observing the nominal reference in Repetition 1, the participant requested rightward lateral changes near curve entry, provided leftward corrections approaching the apex, and pressed rightward buttons before curve exit during Repetition 2. Each feedback event modified the deployed reference online, while the actual trajectory remained close to the updated reference, showing tracking performance. The driver showed a similar phase-dependent pattern during the following repetitions but required fewer and fewer corrections. The final reference exhibited an outside--inside--outside pattern over the left-turn curve. This example illustrates online adaptation of a continuously varying preferred path over curve phase beyond a constant lateral offset.

\begin{figure*}[t]
\centering
\includegraphics[width=0.95\textwidth]{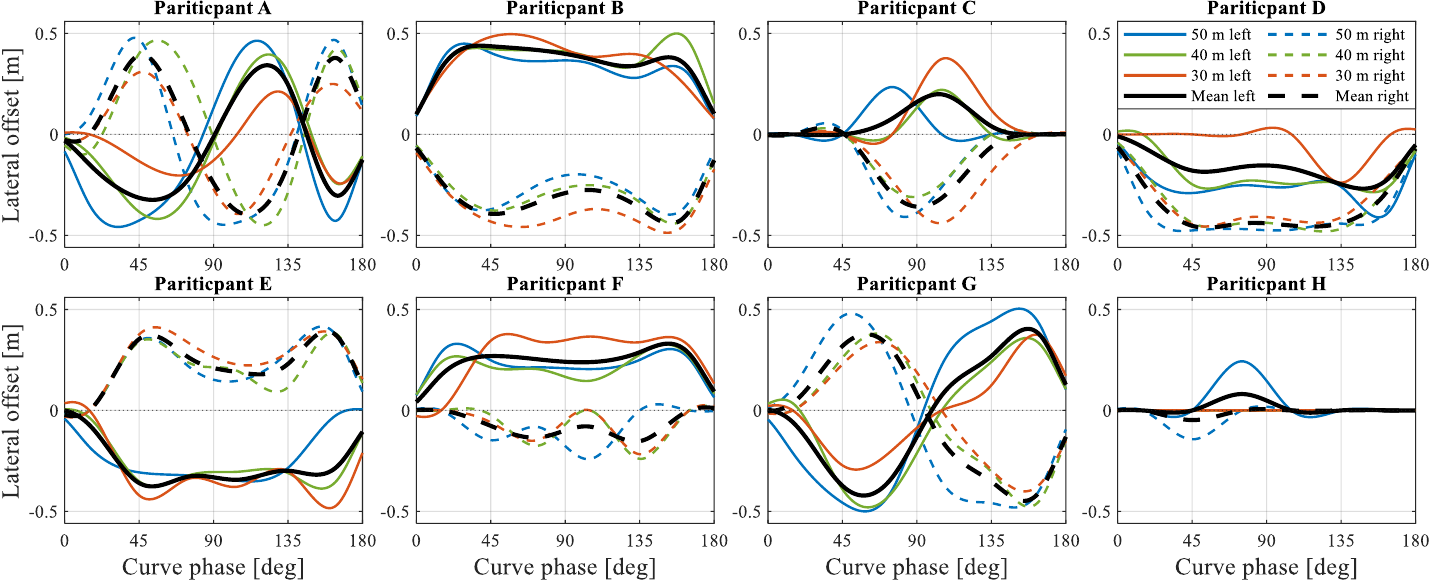}
\vspace{-3mm}
\caption{Final learned lateral references across the representative participants and all road contexts. Positive and negative offsets indicate leftward and rightward displacement from the centerline.}
\label{fig:figure 4}
\vspace{-2mm}
\end{figure*}

Fig.~\ref{fig:figure 4} presents the final learned references for 8 representative participants selected to capture distinct characteristics. The remaining 8 participants exhibited qualitatively similar profiles to these representative cases. Positive and negative offsets indicate road-left and road-right displacement. Participants A and G exhibit outside--inside--outside and outside--inside transitions in both turn directions. Participant B has a broadly inside-biased reference, while Participant E possesses outside-biased preference. Participant C shows an inward offset preference near the apex. Participant D retains a lane-relative rightward bias in both directions, with larger offsets in right turns, showing that references need not rely solely on curve inside and outside. Participant F has a clear inner preference in left turns with near-centerline references in right turns. Participant H retains centerline references at 40 and 30 m curve radii, but exhibits localized deviations within the 50 m curved segments. These results demonstrate both participant differences and context-dependent variation within a participant.

As references were learned independently for each road context, we examined whether the resulting profiles retained participant-associated structure across radii. We compared entire lateral-offset profiles, including offset, sign, amplitude, and phase-dependent variation, and analyzed both turns separately. Final references were evaluated at 361 uniformly spaced curve phases. For each participant, the reference at one radius was reconstructed from the pointwise mean of that participant's other two-radius references (Personal). Phase-normalized root-mean-square error (RMSE) was averaged over the three held-radius folds within each participant. Confidence intervals (CI) used 100,000 participant-level bootstrap resamples, and permutation p-values used the add-one correction. Different comparison subjects were the centerline (Centerline) and the mean reference of the other 15 participants at the same target radius and turn direction (Other). Table~\ref{tab:table 2} reports the cross-radius reference reconstruction result across participants. 
Personal yielded mean RMSEs of 10.66~cm for left turns (95\% CI [8.94, 12.14]) and 8.77~cm for right turns ([7.20, 10.87]). 
Other produced 20.09~cm and 20.41~cm, and the Centerline yielded 19.70~cm and 20.53~cm. To test participant association, we fixed identities at 50~m data and independently mixed participant labels at 40 and 30~m, applying each radius's shuffle jointly to left and right turns. Across 100,000 permutations, randomized correspondence yielded mean errors of 23.40~cm and 23.80~cm. No permutation yielded a group-level RMSE at or below the observed Personal value in either direction (both Holm-adjusted $p\approx2.0\times10^{-5}$). These results strongly support participant-associated structure in the complete reference profiles across road geometry.

\begin{table}[t]
\caption{Cross-radius reference reconstruction RMSE (cm) across participants.}
\label{tab:table 2}
\centering
\small
\setlength{\tabcolsep}{3pt}
\renewcommand{\arraystretch}{1.05}

\begin{tabular}{lcccccc}
\toprule
& \multicolumn{3}{c}{Left turns} & \multicolumn{3}{c}{Right turns} \\
\cmidrule(lr){2-4}\cmidrule(lr){5-7}

Participant &
\makecell{Personal} &
\makecell{Other} &
\makecell{Center\\line} &
\makecell{Personal} &
\makecell{Other} &
\makecell{Center\\line} \\

\midrule
Group mean & 10.66 & 20.09 & 19.70 & 8.77 & 20.41 & 20.53 \\
\bottomrule
\end{tabular}
\end{table}

\subsection{Behavioral, Subjective, and Physiological Evidence}
\begin{figure}[htbp]
\centering
\includegraphics[width=0.80\linewidth]{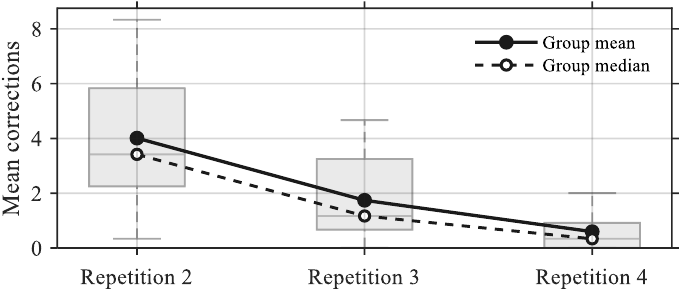}
\vspace{-3mm}
\caption{Behavioral decreasing correction demand over repetitions.}
\label{fig:figure 5}
\vspace{-1mm}
\end{figure}

Fig.~\ref{fig:figure 5} summarizes correction demands over the three correction-enabled repetitions. The number of corrections was averaged across the six contexts. The boxes show the resulting between-participant distributions, while the solid and dashed lines represent the group mean and median. Both statistics decreased monotonically, and the distribution contracted in the final repetition. An exact Friedman test indicated differences across repetitions ($p<0.001$, Kendall's $W=0.972$). Exact two-sided Wilcoxon signed-rank comparisons were significant for all three contrasts after Holm correction (all $p<0.001$), using average ranks for tied absolute differences and excluding zero paired differences. The mean R2--R4 reduction was 3.42 corrections per drive (95\% CI [2.58, 4.28]), equivalent to an 85.2\% reduction in the cohort mean (95\% CI [78.7\%, 90.9\%]). All 16 participants showed a gradually decreasing trend that represents direct behavioral evidence consistent with progressive alignment of the learned reference with their individually preferred paths during automation--interaction. 

Subjective responses also supported the behavioral result. Table~\ref{tab:table 3} reports the survey summary, obtained by averaging each questionnaire item over the six contexts for each driver and then calculating the group statistics. All six item values are above 6.00 on the seven-point scale. The two primary preference measures (Q1 and Q2) have mean and median scores of at least 6.31 and 6.42. Ratings of reduced correction need, trust, and perceived safety were also consistently positive. 

\begin{table}[t]
\caption{Subjective evaluation of the Learned References. Scores range from 1 (strongly disagree) to 7 (strongly agree). SD means the standard deviation.}
\label{tab:table 3}
\centering
\small
\setlength{\tabcolsep}{3pt}
\renewcommand{\arraystretch}{1.1}
\begin{tabular}{clcc}
\toprule
Item & Short description & Mean $\pm$ SD & Median \\
\midrule
Q1 & Preferred-path match & $6.35\pm0.49$ & 6.42 \\
Q2 & Would reuse final path & $6.31\pm0.61$ & 6.42 \\
Q3 & Reduced need to press & $6.20\pm0.69$ & 6.33 \\
Q4 & Almost no further correction & $6.21\pm0.69$ & 6.25 \\
Q5 & Preference-consistent trust & $6.23\pm0.64$ & 6.33 \\
Q6 & Perceived safety and comfort & $6.30\pm0.65$ & 6.50 \\
\bottomrule
\end{tabular}
\end{table}

\begin{figure}[htbp]
\centering
\includegraphics[width=\linewidth]{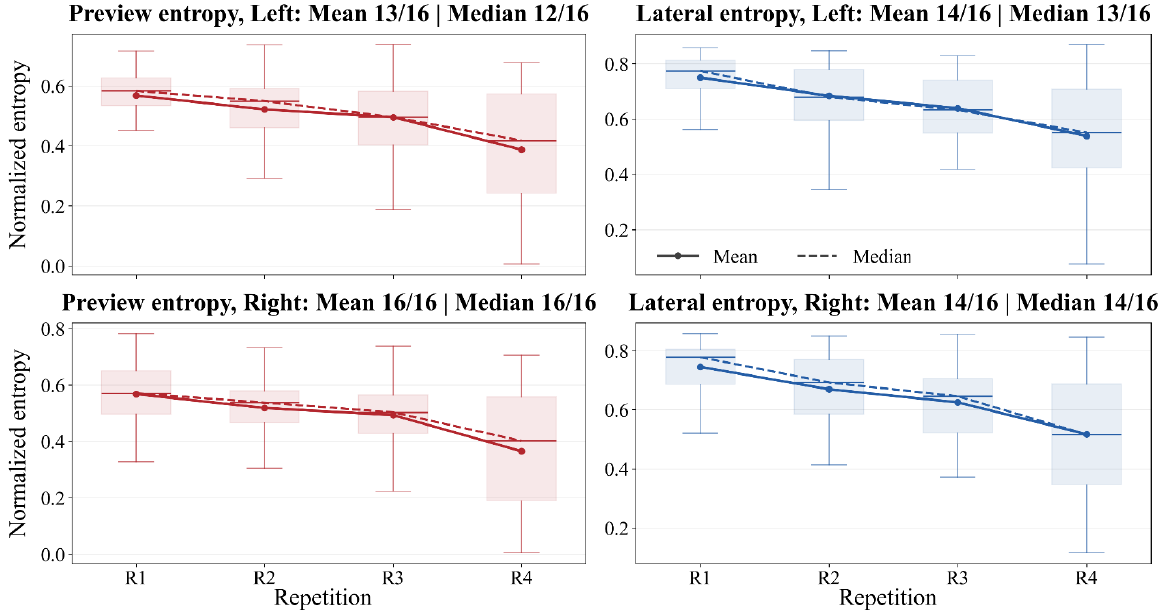}
\vspace{-6mm}
\caption{Normalized preview and lateral gaze entropy over repeated interactions. R1--R4 indicate Repetitions~1--4.}
\label{fig:figure 6}
\vspace{-2mm}
\end{figure}

Fig.~\ref{fig:figure 6} provides complementary gaze evidence. Normalized gaze entropy was calculated separately along the preview and lateral dimensions for both turn directions. From Repetition 1 to 4, the group means of preview entropy decreased by 31.8\% in left turns and 35.7\% in right turns. Lateral entropy decreased by 28.1\% and 30.6\%, respectively. Across all four gaze metrics, negative fitted slopes were observed in at least 13 of 16 drivers (81.3\%) for the mean and 12 of 16 drivers (75.0\%) for the median. These reductions indicate a less dispersed and less exploratory visual search during automated driving, as personalization progressed. 

Repeated exposures may contribute to the observed gaze trends and cannot be fully separated from personalization in the present design. However, participants experienced enough practice before data collection, the six road contexts were randomized, and consistent convergence was observed across multimodal complementary measures: fewer and fewer directional corrections, explicit preference agreement, and reduced gaze entropy. These aggregate results collectively support the conclusion that the online update progressively aligned the lateral reference with individual driver preferences.

\section{Conclusions and Future Work}
This letter presented a safe online IOC framework that learns driver-preferred lateral references from intermittent directional corrections. A curve-phase-dependent full-state reference produced an exact and affine control gradient in the unknown reference parameters, enabling each correction to generate a linear preference constraint. A compact polytope refinement, continuous spline-envelope enforcement, and offline worst-case qualification maintained each deployed reference and its tracked trajectory within safe limits. Human-in-the-loop experiments across 16 licensed participants and diverse road contexts demonstrated decreasing correction demand, positive preferred-reference agreement ratings, reduced gaze entropy, and distinct characterized references across drivers. 
References learned independently across road geometry retained participant-associated structure. These findings support supervisory personalization for driver preference through directional feedback. Evaluation was limited to some contexts and lateral references. Future work will combine longitudinal references and evaluate context-conditioned adaptation with unseen road geometries and larger populations in real vehicles.

\bibliographystyle{IEEEtran}
\bibliography{references}

@article{ard2025energy,
  title={Energy-Efficient Automated Driving for Everyday Maneuvers: Fundamentals to Experimentation},
  author={Ard, Tyler and Han, Jihun and Gupta, Prakhar and Karbowski, Dominik and Jia, Yunyi and Vahidi, Ardalan},
  journal={IEEE Control Syst. Lett.},
  volume={9},
  pages={9--14},
  year={2025},
  publisher={IEEE}
}

@article{yang2021personalized,
  title={A personalized human-like lane-changing trajectory planning method for automated driving system},
  author={Yang, Shuo and Zheng, Hongyu and Wang, Junmin and El Kamel, Abdelkader},
  journal={IEEE Trans. Veh. Technol.},
  volume={70},
  number={7},
  pages={6399--6414},
  year={2021},
  publisher={IEEE}
}

@article{igneczi2024curve,
  title={Curve trajectory model for human preferred path planning of automated vehicles},
  author={Igneczi, Gergo Ferenc and Horvath, Erno and Toth, Roland and Nyilas, Krisztian},
  journal={Automot. Innov.},
  volume={7},
  number={1},
  pages={59--70},
  year={2024},
  publisher={Springer}
}

@inproceedings{kim2026personalized,
  title={Personalized Path-tracking Model Predictive Control with Consistent Preview Integration for Lane-Keeping Automation},
  author={Kim, Jaeyoon and Lee, Yu Chul and Wang, Junmin},
  booktitle={2026 IEEE 19th International Conference on Advanced Motion Control (AMC)},
  pages={1--6},
  year={2026},
  organization={IEEE}
}

@article{nan2025safe,
  title={Safe and interpretable human-like planning with transformer-based deep inverse reinforcement learning for autonomous driving},
  author={Nan, Jiangfeng and Zhang, Ruzheng and Yin, Guodong and Zhuang, Weichao and Zhang, Yilong and Deng, Weiwen},
  journal={IEEE Trans. Autom. Sci. Eng.},
  volume={22},
  pages={12134--12146},
  year={2025},
  publisher={IEEE}
}

@article{schnelle2016driver,
  title={A driver steering model with personalized desired path generation},
  author={Schnelle, Scott and Wang, Junmin and Su, Haijun and Jagacinski, Richard},
  journal={IEEE Trans. Syst. Man Cybern.: Syst.},
  volume={47},
  number={1},
  pages={111--120},
  year={2016},
  publisher={IEEE}
}

@article{ran2023online,
  title={Online personalized preference learning method based on in-formative query for lane centering control trajectory},
  author={Ran, Wei and Chen, Hui and Xia, Taokai and Nishimura, Yosuke and Guo, Chaopeng and Yin, Youyu},
  journal={Sensors},
  volume={23},
  number={11},
  pages={5246},
  year={2023},
  publisher={MDPI}
}

@article{jin2022learning,
  title={Learning from human directional corrections},
  author={Jin, Wanxin and Murphey, Todd D and Lu, Zehui and Mou, Shaoshuai},
  journal={IEEE Trans. Robot.},
  volume={39},
  number={1},
  pages={625--644},
  year={2023},
  publisher={IEEE}
}

@article{xie2026safe,
  title={Safe mpc alignment with human directional feedback},
  author={Xie, Zhixian and Zhang, Wenlong and Ren, Yi and Wang, Zhaoran and Pappas, George J and Jin, Wanxin},
  journal={IEEE Trans. Robot.},
  year={2026},
  publisher={IEEE}
}

@article{vasile2023comfort,
  title={Comfort and safety in conditional automated driving in dependence on personal driving behavior},
  author={Vasile, Laurin and Dinkha, Naramsen and Seitz, Barbara and D{\"a}sch, Christoph and Schramm, Dieter},
  journal={IEEE Open J. Intell. Transp. Syst.},
  volume={4},
  pages={772--784},
  year={2023},
  publisher={IEEE}
}

@article{nan2023long,
  title={A long-term actor network for human-like car-following trajectory planning guided by offline sample-based deep inverse reinforcement learning},
  author={Nan, Jiangfeng and Deng, Weiwen and Zhang, Ruzheng and Wang, Ying and Ding, Juan},
  journal={IEEE Trans. Autom. Sci. Eng.},
  volume={21},
  number={4},
  pages={7094--7106},
  year={2023},
  publisher={IEEE}
}

@article{ma2021drivers,
  title={Drivers trust, acceptance, and takeover behaviors in fully automated vehicles: Effects of automated driving styles and driver’s driving styles},
  author={Ma, Zheng and Zhang, Yiqi},
  journal={Accid. Anal. \& Prev.},
  volume={159},
  pages={106238},
  year={2021},
  publisher={Elsevier}
}

@article{igneczi2025modeling,
  title={Modeling Human Lane Following Behavior},
  author={Igneczi, Gergo and T{\'o}th, Roland and Horv{\'a}th, Ern{\H{o}} and Nyilas, Kriszti{\'a}n},
  journal={IEEE Access},
  volume={13},
  pages={214940--214959},
  year={2025},
  publisher={IEEE}
}

@article{yang2026onlinepolicy,
  author  = {Jiaxin Yang and Hui Chen and Shaoka Su and Chaopeng Guo and Youyu Yin},
  title   = {Online Policy Adaptation for Personalized Lane-Keeping via Driver Intervention Guided Reinforcement Learning},
  journal = {IEEE Robot. Autom. Lett.},
  year    = {2026},
  volume  = {11},
  pages   = {1898--1905},
  publisher={IEEE}
}

@article{liu2025stage,
  author  = {Zihao Liu and Xing Liu and Yizhai Zhang and Panfeng Huang},
  title   = {{STAGE}: {ST}yle-Controllable Action {GE}neration for Personalized Autonomous Driving},
  journal = {IEEE Robot. Autom. Lett.},
  year    = {2026},
  number={2},
  volume  = {11},
  pages   = {2130--2137},
}

@article{sun2024energy,
  title={Energy-efficient trajectory optimization of autonomous driving systems with personalized driving style},
  author={Sun, Jinhong and Liu, Hebing and Wang, Heshou and Cheng, Ka Wai Eric},
  journal={IEEE Trans. Ind. Inform.},
  volume={21},
  number={2},
  pages={1026--1037},
  year={2024},
  publisher={IEEE}
}

@article{zhou2025privacy,
  title={Privacy-Preserving Personalized Autonomous Vehicle Lane Change Using Inverse Reinforcement Learning},
  author={Zhou, Zhaodong and Chen, Jun},
  journal={IEEE Trans. Veh. Technol.},
  volume={75},
  number={4},
  pages={5376--5387},
  year={2025},
  publisher={IEEE}
}

@inproceedings{zhou2026personalized,
  title={Personalized MPC for Autonomous Vehicle Lateral Motion Control via Inverse Reinforcement Learning},
  author={Zhou, Zhaodong and Tao, Mingyuan and Qiu, Jiayi and Zhang, Peng and Xu, Meng and Sun, Yong and Chen, Jun},
  booktitle={2026 American Control Conference (ACC)},
  pages={4643--4648},
  year={2026},
  organization={IEEE}
}

@article{peng2025user,
  title={User comfort and naturalness of automated driving: The effect of vehicle kinematic and proxemic factors on subjective response},
  author={Peng, Chen and Wei, Chongfeng and Solernou, Albert and Hagenzieker, Marjan and Merat, Natasha},
  journal={Appl. Ergon.},
  volume={122},
  pages={104397},
  year={2025},
  publisher={Elsevier}
}

@article{yang2025human,
  title={Human-guided continual learning for personalized decision-making of autonomous driving},
  author={Yang, Haohan and Zhou, Yanxin and Wu, Jingda and Liu, Haochen and Yang, Lie and Lv, Chen},
  journal={IEEE Trans. Intell. Transp. Syst.},
  volume={26},
  number={4},
  pages={5435--5447},
  year={2025},
  publisher={IEEE}
}

@inproceedings{korkmaz2025mile,
  title={Mile: Model-based intervention learning},
  author={Korkmaz, Yigit and B{\i}y{\i}k, Erdem},
  booktitle={2025 IEEE International Conference on Robotics and Automation (ICRA)},
  pages={15673--15679},
  year={2025},
  organization={IEEE}
}

@article{liu2025takead,
  title={TakeAD: Preference-based post-optimization for end-to-end autonomous driving with expert takeover data},
  author={Liu, Deqing and Gao, Yinfeng and Qian, Deheng and Zhang, Qichao and Ye, Xiaoqing and Han, Junyu and Zheng, Yupeng and Liu, Xueyi and Xia, Zhongpu and Ding, Dawei and others},
  journal={IEEE Robot. Autom. Lett.},
  volume={11},
  number={2},
  pages={1738--1745},
  year={2026},
  publisher={IEEE}
}

@article{hagenow2021informing,
  title={Informing real-time corrections in corrective shared autonomy through expert demonstrations},
  author={Hagenow, Michael and Senft, Emmanuel and Radwin, Robert and Gleicher, Michael and Mutlu, Bilge and Zinn, Michael},
  journal={IEEE Robot. Autom. Lett.},
  volume={6},
  number={4},
  pages={6442--6449},
  year={2021},
  publisher={IEEE}
}

@article{patel2025robot,
  title={Robot behavior personalization from sparse user feedback},
  author={Patel, Maithili and Chernova, Sonia},
  journal={IEEE Robot. Autom. Lett.},
  volume={10},
  number={5},
  pages={4580--4587},
  year={2025},
  publisher={IEEE}
}

@article{hu2025accelerating,
  title={Accelerating the evolution of personalized automated lane change through lesson learning},
  author={Hu, Jia and Lei, Mingyue and Wang, Haoran and Liu, Zeyu and Yang, Fan},
  journal={IEEE Trans. Intell. Transp. Syst.},
  volume={26},
  number={10},
  pages={17161--17172},
  year={2025},
  publisher={IEEE}
}

@article{karagulle2024safe,
  title={A safe preference learning approach for personalization with applications to autonomous vehicles},
  author={Karagulle, Ruya and Ar{\'e}chiga, Nikos and Best, Andrew and DeCastro, Jonathan and Ozay, Necmiye},
  journal={IEEE Robot. Autom. Lett.},
  volume={9},
  number={5},
  pages={4226--4233},
  year={2024},
  publisher={IEEE}
}

\end{document}